%% file: AnonymousSubmission2027.tex
\pdfoutput=1
\documentclass[letterpaper]{article}
\usepackage[preprint]{aaai2027}
\usepackage[hyphens]{url}
\usepackage{graphicx}
\usepackage{natbib}
\usepackage{caption}
\usepackage{algorithm}
\usepackage{algorithmic}
\usepackage{newfloat}
\usepackage{listings}
\DeclareCaptionStyle{ruled}{labelfont=normalfont,labelsep=colon,strut=off}
\floatstyle{ruled}
\newfloat{listing}{tb}{lst}{}
\floatname{listing}{Listing}
\usepackage{booktabs}

\usepackage{enumitem}
\usepackage{amsmath}
\usepackage{colortbl}
\usepackage{multirow}
\usepackage{amssymb}
\usepackage{amsthm}
\usepackage{nicefrac}
\usepackage{microtype}
\newtheorem{proposition}{Proposition}

\title{Hierarchical Gradient-Informed Reinforcement Learning for Scalable and Partially Observable Dynamic Resource Allocation}
\author{
    Yanchen Zhu\textsuperscript{\rm 1},
    Qiongyan Wang\textsuperscript{\rm 1},
    Songxin Lei\textsuperscript{\rm 2},
    Fugee Tsung\textsuperscript{\rm 2},
    Lei Li\textsuperscript{\rm 1,2}\corresponding,
    Yuxuan Liang\textsuperscript{\rm 1}\corresponding
}
\affiliations{
    \textsuperscript{\rm 1}The Hong Kong University of Science and Technology (Guangzhou), Guangzhou, China\\
    \textsuperscript{\rm 2}The Hong Kong University of Science and Technology, Hong Kong SAR, China\\
    yzhu156@connect.hkust-gz.edu.cn, qwang650@connect.hkust-gz.edu.cn,\\
    slei924@connect.ust.hk, season@ust.hk, thorli@ust.hk, yuxuanliang@hkust-gz.edu.cn
}

\begin{document}

\maketitle

\begin{abstract}
Dynamic resource allocation problems (DRAPs) arise in critical domains such as transportation and energy management, and pose significant challenges in scalability and partial observability when formulated as large-scale multi-agent decision-making tasks. We propose \textbf{Hierarchical Gradient-Informed Reinforcement Learning (HGRL)}, a unified framework that integrates hierarchical multi-agent reinforcement learning with a Global Demand Inference Network (GDI-Net). HGRL decomposes DRAPs into multi-scale subproblems to enable scalable coordination across large environments, while GDI-Net mitigates partial observability by inferring global demand patterns and gradient-informed decision signals from local observations. By jointly structuring both agent coordination and decision signals, HGRL achieves robust performance across different MARL backbones. Experiments on synthetic and real-world traffic and crowd flow datasets demonstrate that HGRL consistently outperforms strong baselines, with substantial improvements in demand coverage and transportation efficiency, and maintains stable performance as the number of agents and environment scale increase.
\end{abstract}

\input{sections/introduction}
\input{sections/related_work}
\input{sections/problem_statement}
\input{sections/method}
\input{sections/experiments}
\input{sections/conclusion}

\section*{Acknowledgments}
This work was supported by National Key R\&D Program of China under Grant \#2024YFA1012700 and National Natural Science Foundation of China \#62572414. This work is also supported by the Guangdong Basic and Applied Basic Research Foundation (No. 2025A1515011994), National Natural Science Foundation of China (No. 62402414), Guangdong Provincial Project 2025D03J0014, Guangzhou Municipal Science and Technology Project (No. 2023A03J0011), the Guangzhou Industrial Information and Intelligent Key Laboratory Project (No. 2024A03J0628), and Guangdong Provincial Key Lab of Integrated Communication, Sensing and Computation for Ubiquitous Internet of Things (No. 2023B1212010007).

\bibliography{HGRL}

\clearpage
\input{sections/appendix}

\end{document}

%% file: sections/introduction.tex
\section{Introduction}

\begin{figure*}[t]
    \centering
    \includegraphics[width=0.9\linewidth]{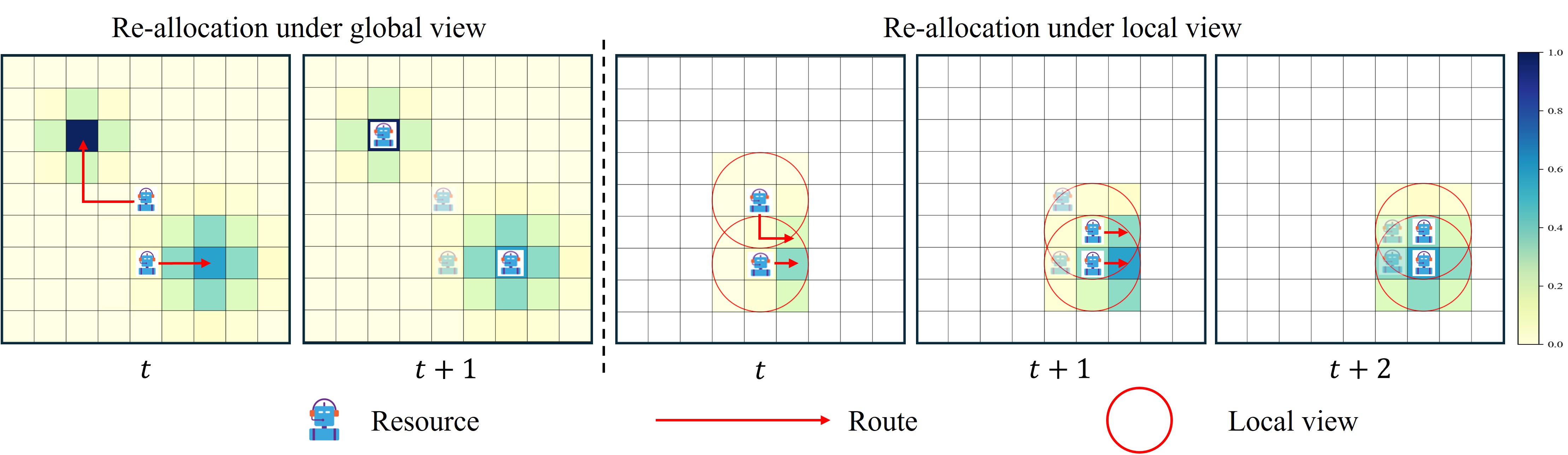}
    \caption{Global and local views of dynamic resource allocation.}
    \label{fig:intro}
\end{figure*}

Efficient resource allocation is a fundamental problem across various domains, including transportation, logistics, energy management, and communication systems. In these settings, optimizing the distribution of resources, such as vehicles, energy units, or servers, ensures that limited resources meet dynamic demands while minimizing operational costs. For instance, in ride-hailing platforms, allocating vehicles to customers in real-time improves user satisfaction and fleet efficiency. As the scale and complexity of these systems continue to grow, solving Resource Allocation Problems (RAP) in real-time becomes increasingly important, especially under strict time constraints.

Depending on the temporal characteristics of the system, RAP can be divided into static and dynamic categories. While static resource allocation \cite{Gendron2009loc, Chen2010loc, Jarboui2013loc} assumes fixed and known demands over time, many real-world applications exhibit high variability and uncertainty, making dynamic resource allocation problems (DRAPs) more representative of practical challenges. DRAPs are common in environments such as smart grids, transportation networks, and emergency response systems, where conditions change rapidly and decisions must be made in real-time to fulfill the demand.

Over the years, dynamic resource allocation problems (DRAPs) have been addressed using traditional methods like Mixed Integer Linear Programming (MILP) and Dynamic Programming. MILP offers exact solutions under predefined constraints and has been applied to lane assignment, bus scheduling, and rail operations~\cite{he2018vehicle, wu2021mitigating, he2014dynamic}. Markov Decision Process (MDP) -based approaches enable sequential decision-making under uncertainty and have been used in traffic signal control and vehicle dispatching~\cite{liu2019switching, ruan2020dynamic, liu2022new}.

Recently, Deep Reinforcement Learning (DRL) has emerged as a flexible alternative for handling complex and uncertain environments~\cite{saadi2025survey}. By learning from interaction, RL adapts to dynamic traffic patterns beyond rule-based strategies. Applications in public transit and bike sharing~\cite{FBS, liu2023reinforcement, guo2024efficient, pan2019deep} show that RL can effectively adjust scheduling policies in response to fluctuating demand, outperforming fixed-frequency approaches.

In this work, we focus on large-scale vehicle dispatching in transportation systems, where a dispatch policy must continuously assign vehicles to requests and reposition vehicles in real time under time-varying demand. This task is inherently challenging due to \textbf{scalability}: dispatch decisions require modeling the coupled spatiotemporal dynamics among many vehicles, requests, and regions, and as the fleet size and service area grow, the state/action spaces and interaction patterns expand combinatorially, making decision-making and learning increasingly complex. Although prior methods have shown promising results in small or moderately sized settings, they often struggle to scale to realistic city-level scenarios, where training becomes inefficient and inference can be too costly under strict latency constraints.
The second challenge is \textbf{partial observability}, as real-world systems suffer from limited sensing. As shown in Figure~\ref{fig:intro}, agents with global views can directly target high-demand areas, while those with only local observations must iteratively adjust, resulting in slower and less effective responses. Although earlier methods perform well under ideal conditions, they often lack robustness when dealing with noisy or incomplete information—common in large-scale resource allocation scenarios.

To address the dual challenges of scalability and partial observability in dynamic resource allocation problems (DRAPs), we propose a hierarchical multi-agent reinforcement learning framework integrated with a Global Demand Inference Network (GDI-Net). Targeting the \textbf{scalability} issue, our framework models DRAPs as a hierarchical multi-agent MDP, drawing inspiration from dynamic programming. Higher-level agents operate at coarse spatial resolutions to make long-term strategic decisions, while lower-level agents handle fine-grained execution. This hierarchical decomposition reduces the effective dimensionality of the state and action spaces, enabling efficient and scalable decision-making across large-scale systems. For the second challenge, GDI-Net infers multi-scale global demand and gradient information from agents’ local observations. By embedding this inferred information—computed via Sobel convolutional kernels—into the agents' state representations, the system enhances global awareness, guides exploration through spatial gradients, and improves overall policy performance under limited or noisy observations.
The contributions of this paper are as follows:
\begin{itemize}[leftmargin=*]
\item We propose a \textbf{Hierarchical Gradient-Informed Reinforcement Learning} (\textbf{HGRL}) under multi-agent reinforcement learning framework for dynamic resource allocation, modeling DRAP as a multi-level multi-agent MDP problem. This approach leverages dynamic programming to manage high-dimensional state and action spaces efficiently, enabling scalable decision-making.
\item We introduce a novel state embedding method that utilizes the Global Demand Inference Network (GDI-Net) to infer multi-scale global demand and gradient information from local observations. This method allows agents to make more informed decisions even with limited local visibility.
\item We validate our approach through experiments on real-world datasets, demonstrating the effectiveness of the proposed framework in improving training efficiency and decision-making accuracy for dynamic resource allocation problems.
\end{itemize}

%% file: sections/related_work.tex
\section{Related Work}

Early DRAP solutions often relied on hand-crafted heuristics and classical optimization. Rule-based or greedy algorithms \cite{sulistyo2025deep, datta2021greedy, kumar2021resource} are simple and fast but struggle in highly dynamic settings due to fixed decision rules. More advanced formulations such as Mixed-integer linear programming (MILP) \cite{he2018vehicle, wu2021mitigating, he2014dynamic} can capture rich constraints and yield optimal allocations for static snapshots, yet solving them exactly is NP-hard and becomes intractable as problem size grows. These approaches lack the adaptability and scalability required for real-time, large-scale DRAPs.

To address these limitations, recent works have adopted RL, which has shown strong adaptability in domains such as power grids and transportation \cite{ren2022multi, FBS, wu2020multi, wei2019presslight, liu2023reinforcement, guo2024efficient}. By learning policies from interaction, RL can adapt to changing demand and resource conditions without explicit modeling of all constraints. However, directly applying flat MARL to large-scale DRAPs suffers from two key challenges: (\emph{i}) the joint state-action space grows exponentially with the number of agents, and (\emph{ii}) coordination becomes difficult in partially observable settings without costly global communication.

To improve scalability and coordination in large-scale MARL, recent works incorporate stronger structural priors. GridNet~\cite{GridNet} employs a grid-wise encoder–decoder with stacked convolutions to embed global demand maps, enabling implicit coordination through large receptive fields. Other approaches adopt explicit structured or hierarchical designs. For example, HMF~\cite{HMF} introduces a two-level hierarchy with attention-based mean-field Q-networks for intra-group coordination and a high-level controller for inter-group decisions, while MDPO~\cite{MDPO} addresses partial observability through decentralized policy optimization with structured neighborhood communication.

More recently, dynamic grouping frameworks such as DyPS~\cite{DyPS} improve coordination by adaptively organizing agents into groups based on their interactions. By structuring inter-agent coordination, DyPS enhances cooperation and scalability, but provides limited guidance on how agents interpret spatial demand or global task structure, especially in highly dynamic and partially observable environments.

In contrast, our approach simultaneously structures both agent coordination and decision signals. By integrating multi-scale global demand inference with gradient-informed spatial guidance in a unified framework, HGRL enables agents to better align local decisions with global demand patterns, leading to scalable and robust performance under partial observability.

%% file: sections/problem_statement.tex
\section{Problem Statement}
\label{sec:problem_statement}
We consider a spatio-temporal resource allocation problem defined on a discrete grid environment
$G=\{1,\dots,|G|\}$ over a finite horizon $P=\{1,\dots,|P|\}$.

\textbf{Demand.}
At each period $p\in P$, each grid cell $g\in G$ is associated with a non-negative demand value
$D_{p,g}$, forming a time-varying demand over the grid.

\textbf{Energy-Constrained Resources.}
Let $N=\{1,\dots,|N|\}$ denote the set of mobile resources.
Each resource $n\in N$ occupies a grid location $l_n^p\in G$ at period $p$ and serves demands within
a spatial service window $\mathcal W(l_n^p)\subseteq G$, subject to a capacity limit $U$.
Cell demand is shared across overlapping service windows without double-counting: letting $c_{n,g}^p\ge 0$ denote the demand at cell $g\in\mathcal W(l_n^p)$ served by resource $n$, the total served demand of resource $n$ at period $p$ satisfies
\begin{equation}
c_n^p = \sum_{g\in\mathcal W(l_n^p)} c_{n,g}^p \le U,
\qquad
\sum_{n:\,g\in\mathcal W(l_n^p)} c_{n,g}^p \le D_{p,g}.
\end{equation}
When service windows do not overlap, $c_n^p$ reduces directly to $\min\!\left\{\sum_{g\in\mathcal W(l_n^p)} D_{p,g},\; U\right\}$.
Each resource is further associated with an energy state $E_n^p\in[0,E_{\max}]$, which constrains
its mobility and evolves according to
\begin{equation}
E_n^{p}
=
E_n^{p-1}
-
\alpha\,\text{Dist}(l_n^{p-1},l_n^{p}),
\qquad
E_n^{p}\ge 0,
\end{equation}
where $\text{Dist}(\cdot)$ denotes the movement cost between grid cells, and $\alpha>0$ denotes the per-unit-distance energy consumption coefficient,
which models physical mobility constraints and limits the feasible action space
of each resource.

\textbf{Optimization Objective.}
The goal is to determine energy-feasible trajectories $\{l_n^p\}$ that maximize the total served
demand while penalizing excessive movement:
\begin{equation}
\label{eq:drap-objective}
\begin{aligned}
\max_{\{l_n^p\}}\quad
& \sum_{p\in P}\sum_{n\in N} c_n^p \\
& {}-\delta\sum_{p=2}^{|P|}\sum_{n\in N}
  \text{Dist}(l_n^{p-1},l_n^{p}),
\end{aligned}
\end{equation}
subject to the shared-demand, capacity, energy-dynamics, and non-negativity constraints above.

\textbf{Complexity.} The above DRAP problem is NP-hard. Proof is provided in Appendix~\ref{NP-hardness}.

%% file: sections/method.tex
\section{Methodology}
\label{sec:methodology}
\begin{figure*}[t]
    \centering
    \includegraphics[width=0.9\linewidth]{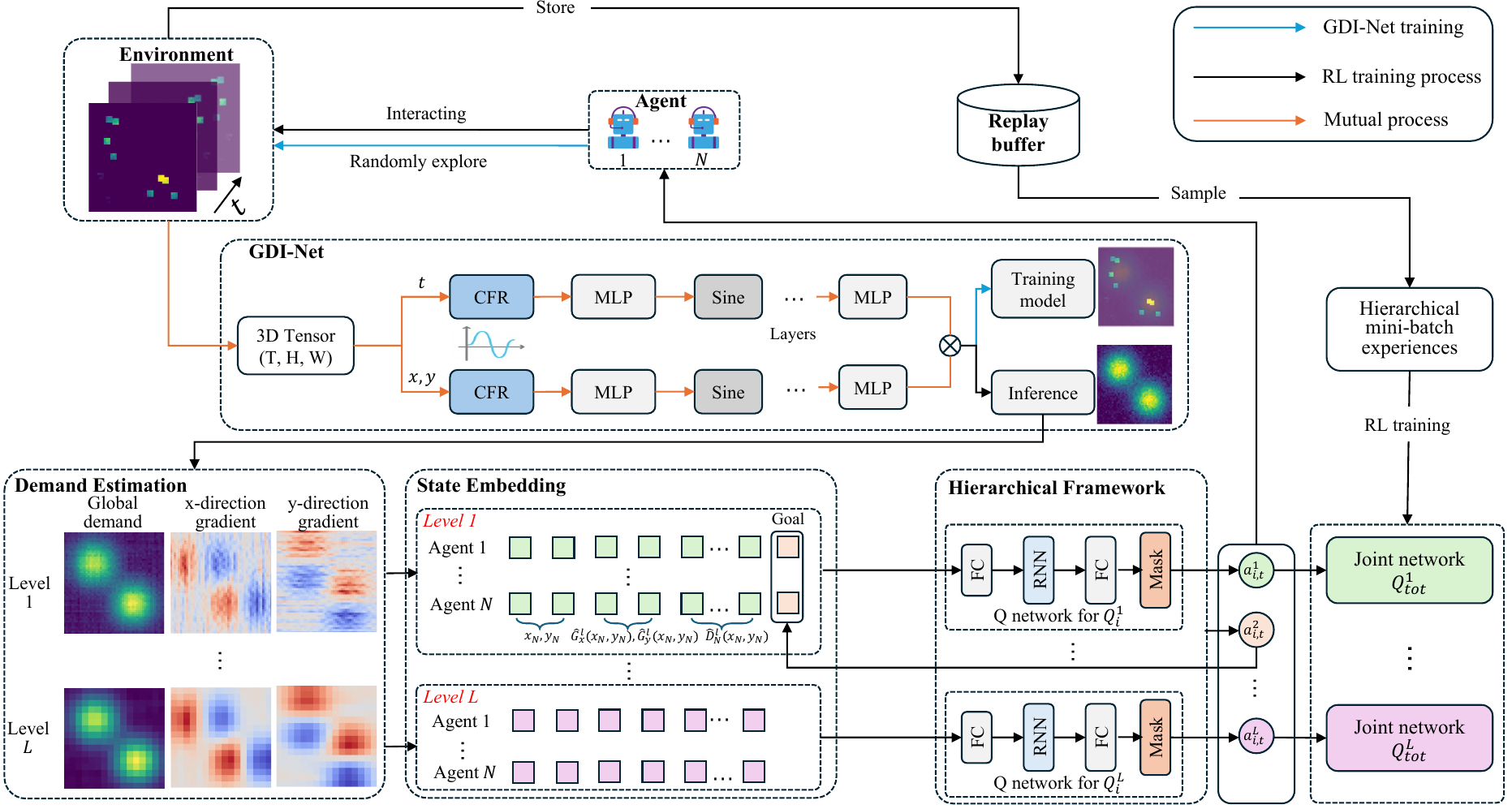}
    \caption{HGRL framework. MLP and RNN denote multilayer perceptron and recurrent neural network, respectively.}
    \label{fig:framework overview}
\end{figure*}

Figure~\ref{fig:framework overview} illustrates the architecture of our proposed model, HGRL, which comprises a Global Demand Inference Network and a multi-level Value-Decomposition Network. This design mitigates partial observability by inferring global demand from local observations~\cite{zhong2025rl} and estimating value functions across multiple abstraction levels. HGRL adopts the centralized training with decentralized execution (CTDE) paradigm, enabling agents to leverage pooled observations and global value decomposition during training while executing policies decentralized from local state embeddings and inferred demand signals.

\subsection{Hierarchical Multi-Agent MDP Framework}

Building on the hierarchical design principle introduced in FuNs~\cite{FuNs}, which decomposes control across temporal scales, we formulate a hierarchical multi-agent reinforcement learning (MARL) framework from a dynamic programming perspective~\cite{wang2024rl}. Decision-making is decomposed across multiple spatial resolution levels, enabling agents to operate with different planning granularities.

Within each demand period $p\in P$, agents execute an episode of $T$ repositioning timesteps indexed by $t\in\{1,\dots,T\}$. At each hierarchical policy level~$\ell\in\{1,\dots,L\}$, the decision process is modeled as a Markov Decision Process (MDP), defined by the tuple $(\mathcal{S}^\ell, \mathcal{A}^\ell, r^\ell, \gamma)$, where $\mathcal{S}^\ell$, $\mathcal{A}^\ell$, and $r^\ell$ denote the state space, action space, and team reward function, respectively, and $\gamma$ is the discount factor.

\textbf{State:} At each level $\ell$, the state $s_i^\ell \in \mathcal{S}^\ell$ for agent $i$ combines local observations and multi-scale demand features inferred by GDI-Net.

\textbf{Hierarchical Action and Policies.}
We design a hierarchical action space across $L$ policy levels. At the lowest level ($\ell=1$), the action $a_i^1$ selects a specific grid cell within the agent's local $w \times w$ window, directly controlling movement. For higher levels ($1 < \ell \le L$), the action $a_i^\ell$ specifies a coarser region as a sub-goal, guiding subordinate policies toward finer-grained execution. Formally, each policy $\pi_i^\ell$ recursively guides its subordinate $\pi_i^{\ell-1}$:
\begin{equation}
\pi_i^\ell(s_i^\ell) =
\begin{cases}
    \text{select fine-scale target}, & \ell = 1, \\
    \text{assign sub-goal region to } \pi_i^{\ell-1}, & 1 < \ell \le L.
\end{cases}
\end{equation}

\textbf{Reward.}
Within a demand period, we define the system-level served demand (coverage) and team movement cost at repositioning step $t$ as
\begin{equation}
\begin{aligned}
C_t &\triangleq \sum_{n\in N} c_n^t,
\qquad
\Delta C_t \triangleq C_t - C_{t-1}, \\
\mathrm{Dist}(t) &\triangleq \sum_{n\in N}\text{Dist}(l_n^{t-1},l_n^{t}).
\end{aligned}
\end{equation}
At the lowest level ($\ell=1$), the team receives an instantaneous shaped reward at each step:
\begin{equation}
r^{1}(t) = \Delta C_t - \delta\,\mathrm{Dist}(t).
\end{equation}
Summing $\Delta C_t$ across the $T$ repositioning steps within a period telescopes (under undiscounted return) to $C_T - C_0$, directly incentivizing higher period-level served demand $C_T$ while penalizing cumulative repositioning distance in alignment with Eq.~\eqref{eq:drap-objective}.

At higher levels ($\ell>1$), decisions are made every $\tau$ steps, and the high-level team reward aggregates lower-level rewards over each interval:
\begin{equation}
R^{\ell}(t) = \sum_{k=0}^{\tau-1}\gamma^{k}\, r^{\ell-1}(t+k),
\end{equation}
enabling higher-level policies to reason over the cumulative effects of lower-level behaviors.

\textbf{Consistency of Hierarchical Reward Objectives.}
Our hierarchical reward design promotes consistency across temporal resolutions by defining each high-level return as a discounted aggregation of lower-level rewards over a decision interval of length $\tau$~\cite{wang2024rl,DyPS}.
Although the discounted aggregation does not strictly telescope when $\gamma<1$, it admits a near-telescoping decomposition with a bounded residual, providing principled support for directional alignment across hierarchy levels.

Specifically, define the discounted aggregation of coverage increments within one decision interval:
\begin{equation}
\Psi(t) \triangleq \sum_{k=0}^{\tau-1}\gamma^{k}\Delta C_{t+k},
\end{equation}
where $k$ indexes timesteps within the high-level decision interval of length $\tau$.
By direct expansion using $\Delta C_{t+k}=C_{t+k}-C_{t+k-1}$, we obtain the exact identity
\begin{equation}
\begin{aligned}
\Psi(t)
&= \gamma^{\tau-1}C_{t+\tau-1}-C_{t-1}
   +\varepsilon_C(t), \\
\varepsilon_C(t)
&= (1-\gamma)\sum_{k=0}^{\tau-2}\gamma^{k} C_{t+k}.
\end{aligned}
\end{equation}
If $0\le C_t \le C_{\max}$ holds for all $t$, then the residual term is bounded as
\begin{equation}
0\le \varepsilon_C(t)\le C_{\max}\big(1-\gamma^{\tau-1}\big),
\end{equation}
which vanishes as $\gamma \to 1$.
In particular, when $\gamma=1$, the residual disappears ($\varepsilon_C(t)=0$) and the aggregation becomes exactly telescoping:
\begin{equation}
\Psi(t)=\sum_{k=0}^{\tau-1}\Delta C_{t+k}=C_{t+\tau-1}-C_{t-1}.
\end{equation}

Moreover, with the lower-level team reward
\begin{equation}
r^{\ell-1}(t)=\Delta C_t-\delta\,\mathrm{Dist}(t),
\end{equation}
the high-level return decomposes as
\begin{equation}
\begin{aligned}
R^{\ell}(t)
&= \sum_{k=0}^{\tau-1}\gamma^{k} r^{\ell-1}(t+k) \\
&= \Psi(t)
   -\delta\sum_{k=0}^{\tau-1}\gamma^{k}\mathrm{Dist}(t+k).
\end{aligned}
\end{equation}
Therefore, up to the bounded residual $\varepsilon_C(t)$ (which vanishes as $\gamma\to1$), maximizing $R^{\ell}(t)$ encourages interval-wise net coverage improvement while preserving the intended movement--coverage trade-off over each decision interval, supporting directional consistency across hierarchy levels.

\subsection{Multi-scale State Embedding via GDI-Net}
\label{sec:GDI-Net}
\subsubsection{Spatiotemporal Demand Representation and Network Design}
GDI-Net generates structured, multi-resolution representations of spatiotemporal demand. The backbone of GDI-Net is built upon the Spatiotemporal Implicit Neural Representation (ST-INR) model~\cite{STINR}. It takes as input sparse observations of a demand tensor $\mathcal{D} \in \mathbb{R}^{|P| \times H \times W}$, where frame $\mathcal{D}_p$ aggregates observed cells at period $p$. To capture spatio-temporal correlations~\cite{Wen2018rl}, GDI-Net decouples and encodes the temporal and spatial dimensions independently.

\textbf{Spatiotemporal Encoding.} To model spatiotemporal demand, GDI-Net separately encodes temporal and spatial coordinates using Fourier features, followed by sine-activated MLPs to capture temporal dynamics and spatial semantics~\cite{ji2020rl}. The resulting embeddings are concatenated to form a unified representation, which estimates demand intensity $\hat{D}(p, x, y)$ and reshapes into a tensor of shape $[|P|, H, W]$.

\textbf{Multi-Resolution Demand Modeling.}
To support hierarchical decision-making, GDI-Net produces demand maps across $S$ spatial scales ($S \ge L$). Specifically, for each scale $s\in\{1,\dots,S\}$, we obtain a coarse-grained map $\hat{D}^s(p, x, y)$ via resolution-specific spatial pooling applied to the base-resolution output:
\[
\hat{D}^s(p,x,y) = \text{Pooling}\big(\hat{D}(p,x',y')\big), \quad (x',y') \in \Omega_s(x,y),
\]
where $\Omega_s(x,y)$ denotes the receptive field for cell $(x,y)$ at scale $s$.

To further guide directional planning, Sobel filters are applied to compute gradient maps $\hat{G}_x^s$ and $\hat{G}_y^s$, capturing horizontal and vertical demand trends~\cite{jiangkaige2024rl}. These multi-scale representations $\{ \hat{D}^s, \hat{G}_x^s, \hat{G}_y^s \}_{s=1}^{S}$ provide the $L$ policy layers with resolution-aligned, demand-aware inputs for coarse-to-fine planning.

\subsubsection{Multi-Scale Alignment and State Embedding}
A core feature of our framework is the structured alignment between GDI-Net's multi-resolution outputs and the hierarchical policy architecture~\cite{Zhang2017rl}. To our knowledge, this is the first attempt to explicitly align multi-scale demand perception with decision layers in hierarchical MARL.

At each policy level $\ell\in\{1,\dots,L\}$, GDI-Net supplies demand intensity $\hat{D}^\ell$ and gradient fields $\hat{G}_x^\ell$, $\hat{G}_y^\ell$ over a spatial grid $\mathcal{G}^\ell$ matching the granularity at which $\pi^\ell$ operates (with adjacent scales $s=\ell,\ell+1$ paired when $S=L+1$). This ensures that agents receive semantically consistent information across decision scales~\cite{cai2024rl}.

To generate coarse-level maps, GDI-Net applies average pooling over finer-scale regions:
\begin{equation}
\begin{aligned}
\hat{D}^{\ell+1}(p,x,y)
&= \frac{1}{|\Omega(x,y)|}
   \sum_{(x',y') \in \Omega(x,y)}
   \hat{D}^\ell(p,x',y'), \\
&\hspace{4em} (x,y) \in \mathcal{G}^{\ell+1},
\end{aligned}
\end{equation}
with spatial gradients approximated accordingly:
\begin{equation}
\begin{aligned}
\hat{G}_{x,y}^{\ell+1}(p,x,y)
&\approx \frac{1}{|\Omega(x,y)|}
  \sum_{(x',y') \in \Omega(x,y)} \\
&\quad \hat{G}_{x,y}^\ell(p,x',y').
\end{aligned}
\end{equation}

This design keeps directional trends and demand densities consistent across layers. High-level policies produce sub-goals over coarser scales, while lower-level agents operate using finer demand maps and gradient cues~\cite{Hu2018rl}. This yields an approximate consistency of expected demand values under hierarchical policies:
\begin{equation}
\begin{aligned}
&\mathbb{E}_{(x,y)\sim\pi^{\ell+1}}
 \left[\hat{D}^{\ell+1}(p,x,y)\right] \\
&\qquad \approx
 \mathbb{E}_{(x',y')\sim\pi^\ell}
 \left[\hat{D}^\ell(p,x',y')\right].
\end{aligned}
\end{equation}

\textbf{State Embedding.} Based on the aligned multi-resolution perception, each agent $i$ at level $\ell < L$ constructs its state embedding from its normalized position $(x_i, y_i)$, local demand and multi-scale gradient values, and the sub-goal $a_i^{\ell+1} \in \mathcal{G}^\ell$ assigned by the upper-level policy:
\begin{equation}
s_i^\ell = \left( x_i, y_i, \hat{D}^\ell(x_i, y_i), \hat{G}_x^\ell(x_i, y_i), \hat{G}_y^\ell(x_i, y_i), a_i^{\ell+1} \right),
\end{equation}
while at the top policy level ($\ell = L$), the external sub-goal term $a_i^{\ell+1}$ is omitted and the coarsest GDI-Net scale provides global directional context. Within each period, the first-order demand change induced by a small movement is dominated by its inner product with the local gradient. Thus, $\nabla\hat D(p,x_i,y_i)$ provides a compact, action-aligned signal without exposing the full demand field; Appendix~\ref{appendix:gradient-justification} formalizes this result. Together with the hierarchical sub-goal, this embedding enables goal-conditioned control under partial observability~\cite{ji2019rl}. Further GDI-Net details are provided in Appendix~\ref{appendix: detailed GDI-Net}.

\subsection{Hierarchical Reinforcement Learning with Value Decomposition Networks}

Our method integrates multi-scale state embeddings from GDI-Net with a layered value-decomposition strategy inspired by Value Decomposition Networks (VDN)~\cite{VDN}. At each hierarchical level $\ell$, agents make decisions based on local state embeddings $s_i^\ell$, combining immediate local observations with GDI-Net's scale-specific demand and gradient features.

At each level $\ell$, agent $i$ computes local Q-values $Q_i^\ell(s_i^\ell,a_i^\ell;\theta_i^\ell)$ via an FC-RNN-FC network. These values sum to a joint level-$\ell$ Q-value:
\begin{equation}
\label{eq:level-joint-value}
Q_{\text{tot}}^\ell(\mathbf{s}^\ell,\mathbf{a}^\ell;\theta^\ell) = \sum_i Q_i^\ell(s_i^\ell,a_i^\ell;\theta_i^\ell),
\end{equation}
where $\mathbf{s}^\ell$ and $\mathbf{a}^\ell$ denote the joint state and action vectors at level $\ell$, respectively.

\subsection{Training}

HGRL couples supervised demand reconstruction with hierarchical policy optimization.

\textbf{GDI-Net reconstruction.}
Let $\mathcal O$ be the set of observed period--cell tuples $(p,x,y)$ pooled across agents. GDI-Net fits the demand field by minimizing the mean squared error on these observations:
\begin{equation}
\label{eq:gdi-reconstruction-loss}
\mathcal{L}_{\mathrm{GDI}}(\phi)
=\frac{1}{|\mathcal O|}\sum_{(p,x,y)\in\mathcal O}
\left(D(p,x,y)-\hat D(p,x,y;\phi)\right)^2.
\end{equation}
This objective trains the multi-scale demand and gradient features supplied to the hierarchical policies~\cite{zhang2014rl,zhang2015rl}.

\textbf{Hierarchical policy learning.}
VDN trains the joint value in Eq.~\eqref{eq:level-joint-value} centrally at each level $\ell$ using trajectories from a replay buffer, while each agent selects actions using its local Q-values. The temporal-difference loss is
\begin{equation}
\label{eq:vdn-training-loss}
\begin{aligned}
\mathcal{L}_{\mathrm{VDN}}(\theta^\ell)
=\mathbb E\Big[\Big(
&r^\ell+\gamma\max_{\mathbf a'}
Q_{\mathrm{tot}}^\ell(\mathbf s',\mathbf a';\theta^{\ell-})\\
&-Q_{\mathrm{tot}}^\ell(\mathbf s,\mathbf a;\theta^\ell)
\Big)^2\Big],
\end{aligned}
\end{equation}
where $r^\ell$ denotes the level-$\ell$ team reward ($r^1$ at $\ell=1$ and $R^\ell$ for $\ell>1$) and $\theta^{\ell-}$ denotes the target-network parameters.

\textbf{Joint and cached optimization.}
GDI-Net can be updated online alongside the level-specific policies from replay trajectories~\cite{zhang2021rl,pan2019deep} or pre-reconstructed from pooled sparse exploration observations to amortize perception overhead during large-scale MARL training (see Section~\emph{Experiments} for our benchmark protocol).

%% file: sections/experiments.tex
\section{Experiments}
\subsection{Experimental Setting}

\textbf{Datasets.} We use three benchmarks:

\begin{itemize}[leftmargin=*]
    \item \textbf{Synthetic Dataset:} For each of 28 periods, we generate a $50\times50$ demand map over normalized coordinates $(\tilde x,\tilde y)\in[0,1]^2$ ($\tilde x = x/49$, $\tilde y = y/49$ for $x,y\in\{0,\dots,49\}$) by summing two Gaussian peaks centered at $(\mu_{x,1},\mu_{y,1})=(0.3,0.3)$ and $(\mu_{x,2},\mu_{y,2})=(0.7,0.7)$—corresponding to grid cells $(15,15)$ and $(35,35)$—with shared normalized standard deviation $\sigma=0.15$:
    \begin{equation}
    D_k(x,y)=
    \exp\left(
    -\frac{(\tilde x-\mu_{x,k})^2+(\tilde y-\mu_{y,k})^2}{2\sigma^2}
    \right),
    \end{equation}
    for $k\in\{1,2\}$. The summed peaks are min--max normalized to $[0,1]$, perturbed by independent Gaussian noise $\epsilon(x,y)\sim\mathcal N(0,(0.05D_{\max})^2)$, and clipped to $[0,1]$, yielding a $[28,50,50]$ tensor with mean normalized density $0.27$.

    \item \textbf{TaxiBJ \cite{TaxiBJ}:} Beijing taxi-flow data discretized into a $64\times64$ grid. We use the first seven days at 30-minute resolution, yielding 336 time periods (days 1--6 for training and day 7 for evaluation).

    \item \textbf{Happy Valley \cite{ruan2020dynamic}:} Hourly crowd-flow data from Beijing Happy Valley on a $51\times108$ grid. We train on September 2018 and evaluate on October 1--8, a held-out holiday period with a realistic temporal distribution shift.
\end{itemize}

\textbf{Observation protocol.} Synthetic and TaxiBJ follow a 6:1 period-level training--evaluation split, while Happy Valley uses the chronological September/October split above; unless otherwise specified, main benchmark evaluations use $N=10$ agents and roll out $T=20$ repositioning steps per demand period, with a $3\times3$ local observation and service window, energy coefficient $\alpha=1$, and initial daily resource energy $E_{\max}$ set to 80, 960, and 240 for Synthetic, TaxiBJ, and Happy Valley, respectively. To amortize perception overhead across MARL runs, GDI-Net pools sparse local observations from random exploration—including observed cells on evaluation dates—to reconstruct cached demand maps for unobserved cells on those same dates, and agents select decentralized actions from local windows and the shared estimates. This transductive protocol evaluates spatial reconstruction under partial observability rather than temporal forecasting.

\textbf{Movement penalty.} We set the movement cost $\delta$ in Eq.~\eqref{eq:drap-objective} on the same scale as each dataset's mean normalized demand density (Table~\ref{tab:delta-defaults}). This ties the cost of a unit move to the typical demand per cell.

\begin{table}[!htb]
    \centering
    \caption{Demand density and default movement penalty.}
    \label{tab:delta-defaults}
    \small
    \begin{tabular}{@{}lcc@{}}
        \toprule
        Dataset & Mean normalized density & Default $\delta$ \\
        \midrule
        Synthetic    & 0.27 & 0.20  \\
        TaxiBJ       & 0.08 & 0.075 \\
        Happy Valley & 0.02 & 0.02  \\
        \bottomrule
    \end{tabular}
\end{table}

\textbf{Evaluation Metrics.} Across evaluation periods $p\in\{1,\dots,|P_{\mathrm{eval}}|\}$ and $N$ agents, let $c_i^p$ denote the terminal served demand of agent $i$ in period $p$ and $(x_{i,p}^{\mathrm{init}},y_{i,p}^{\mathrm{init}})\to(x_{i,p}^{\mathrm{end}},y_{i,p}^{\mathrm{end}})$ its episode displacement. We evaluate \textbf{Average Coverage (AC)}, \textbf{Average Transportation Distance (ATD)}, and the composite objective \textbf{Obj.}:
\begin{equation}
\mathrm{AC}=
\frac{1}{N|P_{\mathrm{eval}}|}\sum_{p=1}^{|P_{\mathrm{eval}}|}\sum_{i=1}^{N}c_i^p,
\end{equation}
\begin{equation}
\begin{aligned}
\mathrm{ATD}
&= \frac{1}{N|P_{\mathrm{eval}}|}\sum_{p=1}^{|P_{\mathrm{eval}}|}\sum_{i=1}^{N}
\Big(|x_{i,p}^{\mathrm{end}}-x_{i,p}^{\mathrm{init}}|\\
&\hspace{9.5em}+|y_{i,p}^{\mathrm{end}}-y_{i,p}^{\mathrm{init}}|\Big),
\end{aligned}
\end{equation}
\begin{equation}
\mathrm{Obj.}=\frac{\mathrm{AC}}{D_{\max}^{\mathrm{eval}}}-\delta\,\mathrm{ATD},
\end{equation}
where $D_{\max}^{\mathrm{eval}}$ is the maximum ground-truth cell demand over the evaluation split. The $(D_{\max}^{\mathrm{eval}},\delta)$ pairs for Synthetic, TaxiBJ, and Happy Valley are $(1,0.20)$, $(1237,0.075)$, and $(1141,0.02)$, respectively.

\textbf{Implementation Details.} All experiments were implemented in Python using PyTorch on a server with an NVIDIA A6000 GPU and AMD 7763 CPU. We train both GDI-Net and all hierarchical Q-networks with RMSprop at an initial learning rate of $1\times10^{-4}$ with validation-scheduled decay for 500k environment steps (batch size 32, replay buffer 20,000, target-network update every 200 steps). Agents use $\epsilon$-greedy exploration with $\epsilon$ linearly annealed from 1.0 to 0.05 over the first 150k steps. In GDI-Net, the temporal and spatial MLPs each have $M=3$ sine-activated hidden layers of 128 units, Fourier encoding dimension $d=2048$, and $S=3$ spatial scales with downsampling ratios $1$, $1/4$, and $1/16$. Each policy level uses a three-layer FC--RNN--FC architecture with a 64-unit GRU across $L=2$ hierarchy levels ($\tau=3$ environment steps): level $\ell=1$ pairs GDI-Net scales 1 and 2 with the sub-goal from level 2, while level $\ell=2$ operates over scales 2 and 3 without an external sub-goal. Code and configuration files will be made publicly available upon publication.

\textbf{Baselines.}
We compare against heuristic methods~\cite{ruan2020dynamic}, classic MARL~\cite{mappo,VDN,QMIX,qplex}, and structured MARL~\cite{GridNet,MDPO,HMF,DyPS}. Learning-based baselines use the same GDI-Net inputs where applicable, excluding the multi-scale gradients unique to HGRL. Appendix~\ref{baselines description} provides method-specific details.

\subsection{Model Comparison}

\begin{table*}[t]
  \centering
  \caption{Results across datasets. Bold and underline mark the best and second-best Obj.\ before rounding.}
  \label{tab:overall_results_score_only}

  \setlength{\tabcolsep}{4pt}
  \renewcommand{\arraystretch}{1.15}

  \begin{tabular*}{\textwidth}{@{\extracolsep{\fill}} ll l ccc ccc ccc}
    \toprule
    \multirow{2}{*}{\textbf{Category}} &
    \multirow{2}{*}{\textbf{Algorithm}} &
    & \multicolumn{3}{c}{\textbf{Synthetic Dataset}} &
      \multicolumn{3}{c}{\textbf{TaxiBJ}} &
      \multicolumn{3}{c}{\textbf{Happy Valley}} \\
    \cmidrule(lr){4-6} \cmidrule(lr){7-9} \cmidrule(lr){10-12}
    & & & \textbf{AC $\uparrow$} & \textbf{ATD $\downarrow$} & \textbf{Obj. $\uparrow$}
        & \textbf{AC $\uparrow$} & \textbf{ATD $\downarrow$} & \textbf{Obj. $\uparrow$}
        & \textbf{AC $\uparrow$} & \textbf{ATD $\downarrow$} & \textbf{Obj. $\uparrow$} \\
    \midrule

    \multirow{3}{*}{Heuristics}
      & Weighted Greedy & & 0.23 & 13.00 & -2.37 & 301.72 & 0.86 & 0.18 & 62.98 & 3.96 & -0.02 \\
      & Weighted MBAP   & & 0.08 & 8.50  & -1.62 & 184.94 & 0.40 & 0.12 & 25.93 & 3.10 & -0.04 \\
      & Weighted EADS   & & 1.11 & 11.65 & -1.22 & 436.64 & 0.20 & 0.34 & 84.08 & 1.62 & 0.04 \\
    \midrule

    \multirow{4}{*}{Classic MARL}
      & MAPPO & & 1.58 & 17.37 & -1.89 & 419.49 & 2.62 & 0.14 & 58.74 & 1.55 & 0.02 \\
      & VDN   & & 5.78 & 4.55  & 4.87  & 569.33 & 0.16 & 0.45 & 73.69 & 1.62 & 0.03 \\
      & QMIX  & & 3.60 & 8.75  & 1.85  & 648.01 & 0.29 & 0.50 & 52.51 & 0.83 & 0.03 \\
      & QPLEX & & 4.69 & 7.13  & 3.26  & 304.90 & 0.09 & 0.24 & 67.25 & 1.87 & 0.02 \\
    \midrule

    \multirow{5}{*}{Structured MARL}
      & GridNet & & 0.43 & 1.55 & 0.12 & 207.55 & 0.62 & 0.12 & 27.08 & 1.42 & 0.00 \\
      & MDPO    & & 2.93 & 18.90 & -0.85 & 615.73 & 0.35 & 0.47 & 63.76 & 0.20 & 0.05 \\
      & HMF     & & 2.77 & 8.81 & 1.01 & 282.87 & 0.04 & 0.23 & 79.80 & 1.06 & 0.05 \\
      & DyPS    & & 6.29 & 5.17 & \underline{5.26} & 802.20 & 0.14 & \underline{0.64} & 86.52 & 0.97 & \underline{0.06} \\
      & \textbf{HGRL (ours)} & &
        6.48 & 4.04 & \textbf{5.67}
        & 923.69 & 0.22 & \textbf{0.73}
        & 150.48 & 2.96 & \textbf{0.07} \\
    \bottomrule
  \end{tabular*}

\end{table*}

\textbf{Overall performance.}
HGRL achieves the highest objective value on all three datasets, exceeding DyPS, the runner-up, by 8\%--29\% in unrounded Obj.\ (Table~\ref{tab:overall_results_score_only}). Both generally outperform unstructured baselines, while gains from GridNet, HMF, and MDPO are less consistent. This contrast favors adaptive grouping and gradient-informed guidance over fixed or coarse coordination under changing demand.

\subsection{Effectiveness of Structured Frameworks}

\begin{table*}[t]
\centering
\caption{Backbone-wise results. Bold and underlined values mark first and second by unrounded Obj.\ within each backbone.}
\label{tab:framework_improvement}

\setlength{\tabcolsep}{4.5pt}
\renewcommand{\arraystretch}{1.0}
\small

\begin{tabular*}{\textwidth}{@{\extracolsep{\fill}} ll ccc ccc ccc}
\toprule
\textbf{Algorithm} & \textbf{Framework}
& \multicolumn{3}{c}{\textbf{Synthetic Dataset}}
& \multicolumn{3}{c}{\textbf{TaxiBJ}}
& \multicolumn{3}{c}{\textbf{Happy Valley}} \\
\cmidrule(lr){3-5} \cmidrule(lr){6-8} \cmidrule(lr){9-11}
& & AC $\uparrow$ & ATD $\downarrow$ & Obj. $\uparrow$
  & AC $\uparrow$ & ATD $\downarrow$ & Obj. $\uparrow$
  & AC $\uparrow$ & ATD $\downarrow$ & Obj. $\uparrow$ \\
\midrule

\multirow{3}{*}{VDN}
& Baseline
& 5.78 & 4.55 & 4.87
& 569.33 & 0.16 & 0.45
& 73.69 & 1.62 & 0.03 \\
& + DyPS
& 6.29 & 5.17 & \underline{5.26}
& 802.20 & 0.14 & \underline{0.64}
& 86.52 & 0.97 & \underline{0.06} \\
& \textbf{+ HGRL (ours)}
& 6.48 & 4.04 & \textbf{5.67}
& 923.69 & 0.22 & \textbf{0.73}
& 150.48 & 2.96 & \textbf{0.07} \\
\midrule

\multirow{3}{*}{QMIX}
& Baseline
& 3.60 & 8.75 & 1.85
& 648.01 & 0.29 & \underline{0.50}
& 52.51 & 0.83 & 0.03 \\
& + DyPS
& 3.70 & 8.37 & \underline{2.03}
& 510.28 & 0.79 & 0.35
& 60.75 & 0.75 & \underline{0.04} \\
& \textbf{+ HGRL}
& 4.56 & 8.65 & \textbf{2.83}
& 1137.94 & 3.02 & \textbf{0.69}
& 153.21 & 1.35 & \textbf{0.11} \\
\midrule

\multirow{3}{*}{QPLEX}
& Baseline
& 4.69 & 7.13 & \underline{3.26}
& 304.90 & 0.09 & \underline{0.24}
& 67.25 & 1.87 & 0.02 \\
& + DyPS
& 3.95 & 8.48 & 2.25
& 311.19 & 0.42 & 0.22
& 109.72 & 0.23 & \underline{0.09} \\
& \textbf{+ HGRL}
& 5.02 & 7.18 & \textbf{3.58}
& 607.58 & 0.86 & \textbf{0.43}
& 134.20 & 1.04 & \textbf{0.10} \\
\midrule

\multirow{3}{*}{MAPPO}
& Baseline
& 1.58 & 17.37 & \underline{-1.89}
& 419.49 & 2.62 & 0.14
& 58.74 & 1.55 & 0.02 \\
& + DyPS
& 0.49 & 13.17 & -2.14
& 479.30 & 0.13 & \underline{0.38}
& 67.50 & 0.05 & \underline{0.06} \\
& \textbf{+ HGRL}
& 3.77 & 18.38 & \textbf{0.09}
& 480.96 & 0.14 & \textbf{0.38}
& 108.34 & 1.36 & \textbf{0.07} \\
\bottomrule
\end{tabular*}
\end{table*}

Table~\ref{tab:framework_improvement} shows that HGRL performs consistently across four MARL backbones and three datasets, so its gains are not VDN-specific. Replacing VDN with QMIX, QPLEX, or MAPPO preserves the overall advantage, indicating that the framework complements different value-decomposition and policy-optimization mechanisms. Unlike DyPS, which structures inter-agent coordination through grouping, HGRL also structures the decision signals through gradient-informed spatial guidance. The two forms of structure are complementary: hierarchy organizes coordination across scales, while gradients align local actions with the inferred global demand geometry.

\subsection{Ablation Study}

\begin{table}[t]
    \centering
    \caption{TaxiBJ component ablation. H: hierarchy; G: gradients.}
    \label{tab:component_ablation}
    \small
    \setlength{\tabcolsep}{2.5pt}
    \renewcommand{\arraystretch}{1.05}
    \begin{tabular}{ccc@{\hspace{5pt}}rrr}
        \toprule
        \textbf{H} & \textbf{G} & \textbf{GDI-Net}
        & \textbf{AC $\uparrow$} & \textbf{ATD $\downarrow$}
        & \textbf{Obj. $\uparrow$} \\
        \midrule
        $\times$     & $\times$     & $\times$     & 386          & 0.26          & 0.29 \\
        $\checkmark$ & $\times$     & $\times$     & 456          & 0.15          & 0.36 \\
        $\times$     & $\checkmark$ & $\times$     & 506          & 0.27          & 0.39 \\
        $\times$     & $\times$     & $\checkmark$ & 642          & \textbf{0.14} & 0.51 \\
        $\checkmark$ & $\checkmark$ & $\times$     & 668          & 0.32          & 0.52 \\
        $\checkmark$ & $\times$     & $\checkmark$ & 881          & 0.40          & \underline{0.68} \\
        $\times$     & $\checkmark$ & $\checkmark$ & 801          & 0.29          & 0.63 \\
        $\checkmark$ & $\checkmark$ & $\checkmark$ & \textbf{924} & 0.20          & \textbf{0.73} \\
        \bottomrule
    \end{tabular}
\end{table}

Table~\ref{tab:component_ablation} reports an independent component-ablation suite on TaxiBJ showing that H, G, and GDI-Net provide complementary benefits, with GDI-Net contributing the largest standalone improvement. Hierarchy expands the coordination scale, gradients supply directional cues, and GDI-Net recovers global context from partial observations. Their combination offers the best overall coverage--efficiency balance, achieving the highest AC (924) and objective value (0.73), closely matching Table~\ref{tab:overall_results_score_only} up to minor run-level ATD variation. Although some reduced variants obtain lower ATD, they sacrifice substantial coverage, showing that movement cost alone does not capture allocation quality. Appendix~\ref{appendix:agent-count-ablation} provides an agent-count sweep.

\subsection{Scalability Analysis}

\textbf{Scalability across agent populations.}
\begin{figure}[t]
    \centering
    \includegraphics[width=\linewidth]{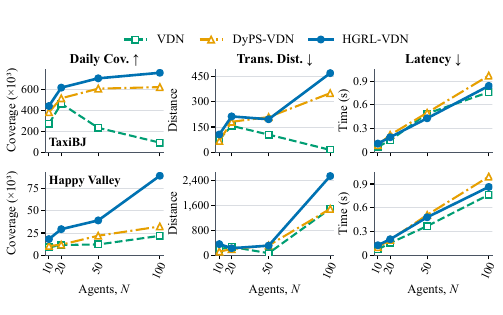}
    \caption{Agent-count scalability on TaxiBJ and Happy Valley.}
    \label{fig:agent_population_scalability}
\end{figure}
\begin{figure}[!b]
    \centering
    \includegraphics[width=\linewidth]{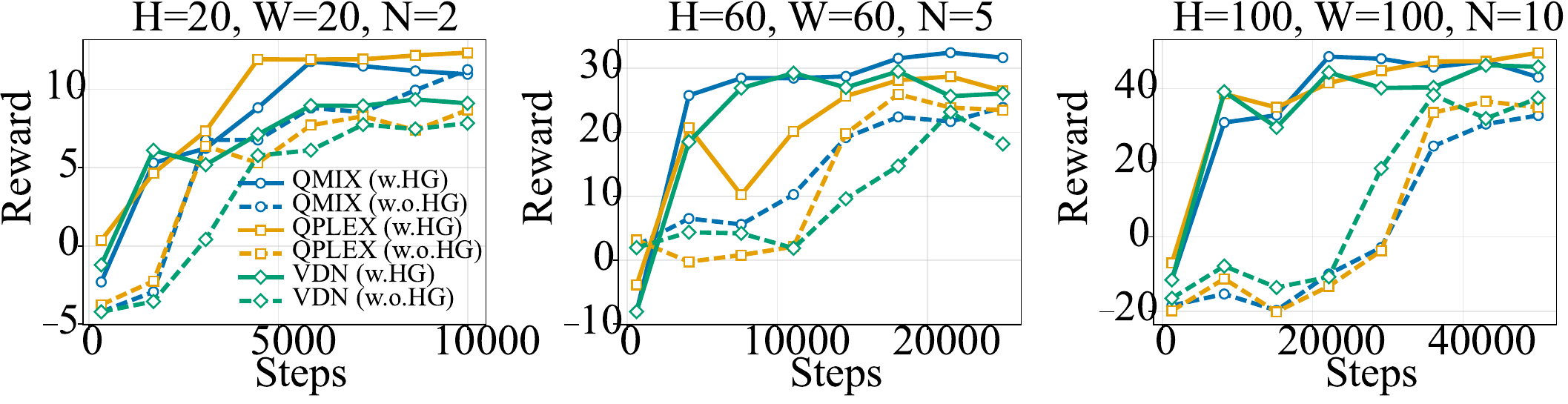}
    \caption{Training scalability with and without HG.}
    \label{fig:scalability_results}
\end{figure}
Figure~\ref{fig:agent_population_scalability} varies the number of agents from 10 to 100. HGRL-VDN achieves the highest raw daily coverage at every tested scale on both datasets, and its coverage continues to grow as the agent population increases. In contrast, adding agents does not consistently improve the unstructured VDN baseline, suggesting that coordination rather than fleet size is the limiting factor. At $N=100$, HGRL-VDN's recorded time is below DyPS-VDN but above VDN, while the coverage gain accompanies a longer transportation distance. Recorded times follow dataset-specific protocols and are compared only within each row. HGRL therefore converts larger agent populations into additional service capacity with a clear coverage--distance trade-off.

\textbf{Scalability across problem sizes.}
Figure~\ref{fig:scalability_results} increases grid size and agent count together. Final rewards are similar with and without HG on the $20\times20$ grid. On the $60\times60$ and $100\times100$ grids, HG generally yields earlier gains and higher final rewards, though the size of the gain varies by backbone.

\subsection{Hyperparameter Study}
\begin{figure}[t]
    \centering
    \includegraphics[width=\columnwidth]{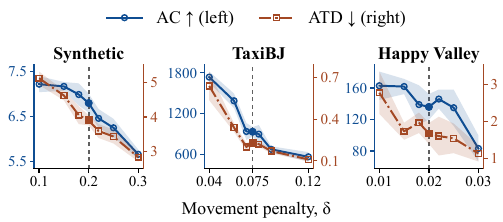}
    \caption{Sensitivity to $\delta$ (mean $\pm$ 1 SEM across seeds). Vertical lines mark dataset defaults.}
    \label{fig:delta-sensitivity}
\end{figure}

Figure~\ref{fig:delta-sensitivity} reports an independent multi-seed sweep over the movement penalty $\delta$ (five seeds per setting; three seeds at the TaxiBJ default $\delta=0.075$, explaining minor differences at the default markers relative to Table~\ref{tab:overall_results_score_only}). On Synthetic, increasing $\delta$ reduces both AC and ATD at every step of the sweep. The real datasets follow the same overall trend, with local variations within seed-level uncertainty: on Happy Valley, raising $\delta$ from 0.020 to 0.022 changes mean AC from 136 to 146 while ATD moves from 1.68 to 1.61.

\subsection{Sensitivity to Observation Sparsity}
In a controlled four-frame diagnostic on Synthetic, we vary the fraction of visible cells and train the same VDN architecture with three gradient scales and no policy hierarchy. Both inputs retain the same observed values; missing cells are either set to zero or reconstructed by GDI-Net. We train the policies for 500{,}000 steps on the reconstructed inputs and evaluate them against ground-truth demand on those four frames to isolate spatial reconstruction quality.

\begin{table}[!htb]
    \centering
    \caption{Allocation under sparse observations on Synthetic (mean $\pm$ SD across three matched seeds).}
    \label{tab:visibility-control}
    \small
    \setlength{\tabcolsep}{2.5pt}
    \begin{tabular}{@{}lcccc@{}}
        \toprule
        & \multicolumn{2}{c}{Zero filling} & \multicolumn{2}{c}{GDI-Net} \\
        \cmidrule(lr){2-3} \cmidrule(l){4-5}
        Visible & AC $\uparrow$ & ATD $\downarrow$ & AC $\uparrow$ & ATD $\downarrow$ \\
        \midrule
        2\%  & $5.84\pm1.13$ & $3.83\pm0.67$ & $6.17\pm0.54$ & $3.57\pm0.18$ \\
        5\%  & $5.90\pm0.64$ & $4.49\pm0.28$ & $6.27\pm0.56$ & $3.62\pm0.23$ \\
        10\% & $5.87\pm1.32$ & $4.39\pm0.33$ & $6.39\pm0.41$ & $3.60\pm0.11$ \\
        \bottomrule
    \end{tabular}
\end{table}

Table~\ref{tab:visibility-control} shows that agents using GDI-Net cover more demand with less endpoint displacement on average at all three visibility levels. At 5\% visibility, for example, AC rises from 5.90 to 6.27 while ATD falls from 4.49 to 3.62.

\subsection{Demand Distribution Shift}
Table~\ref{tab:distribution-shift} compares the training and evaluation periods in Happy Valley's top-10\% salient regions (Appendix~\ref{appendix:distribution-shift}). Gradients have lower JS divergence than raw demand values ($0.011$ vs.\ $0.038$) and higher Pearson magnitude correlation ($0.77$ vs.\ $0.70$; unrounded $0.766$ vs.\ $0.698$). Thus, gradient structure remains more transferable under the holiday shift, helping explain HGRL's robustness.

\begin{table}[!htb]
    \centering
    \caption{Happy Valley holiday shift.}
    \label{tab:distribution-shift}
    \small
    \begin{tabular}{@{}lcc@{}}
        \toprule
        Signal & JS divergence $\downarrow$ & Pearson $r$ $\uparrow$ \\
        \midrule
        Demand value       & $0.038\pm0.017$ & $0.70\pm0.05$ \\
        Gradient magnitude & $0.011\pm0.003$ & $0.77\pm0.05$ \\
        \bottomrule
    \end{tabular}
\end{table}

%% file: sections/conclusion.tex
\section{Conclusion}
We proposed \textbf{HGRL} for large-scale, partially observable DRAPs. Its hierarchy coordinates agents across spatial scales, while GDI-Net infers demand gradients from local observations to guide their movements. On synthetic and real-world datasets, HGRL improves the trade-off between coverage and travel cost across MARL backbones, and HGRL-VDN extends coverage as the fleet grows. In Happy Valley, spatial demand gradients remain more stable than raw demand across the holiday shift. Appendix~\ref{appendix:limitations} discusses extensions beyond region-level demand coverage.

%% file: sections/appendix.tex
\appendix
\setcounter{secnumdepth}{1}

\section{Proof of NP-hardness}
\label{NP-hardness}

\textbf{Theorem.} The dynamic resource allocation problem, as defined in the \emph{Problem Statement} section, is NP-hard.

\textbf{Proof.} We establish the result via a polynomial-time reduction from the classical Maximum Coverage Problem (MCP)~\cite{feige1998threshold}, which is known to be NP-hard.

\textbf{Maximum Coverage Problem (MCP).}
Given a ground set of elements $\mathcal E=\{e_1,e_2,\dots,e_m\}$, a collection of subsets $\mathcal S=\{S_1,S_2,\dots,S_r\}$ with each $S_j\subseteq \mathcal E$, and an integer budget $k$, the goal is to select at most $k$ subsets from $\mathcal S$ so as to maximize $\big|\bigcup_{j\in J} S_j\big|$ over $J\subseteq\{1,\dots,r\}$ with $|J|\le k$.

To reduce MCP to our setting, we construct an instance with a single time period ($|P|=1$) and $|N|=k$ mobile resources. Each element $e_q\in \mathcal E$ is mapped to a distinct demand cell $g_q\in G$ with unit demand $D_{1,g_q}=1$, while all remaining grid cells have zero demand. Each subset $S_j\in\mathcal S$ is associated with a candidate location $\tilde l_j\in G$ whose service window covers exactly $\{g_q : e_q\in S_j\}$ among the unit-demand cells (obtainable in polynomial time by embedding the incidence structure into a grid with non-overlapping dummy padding or equivalent neighborhood indexing). Each resource $n\in N$ is assigned capacity $U \ge m$, initial energy $E_{\max}$ large enough to reach any candidate location, and movement penalty $\delta=0$.

Because cell demand $D_{1,g_q}=1$ is shared across overlapping service windows without double-counting ($\sum_{n:\,g_q\in\mathcal W(l_n^1)} c_{n,g_q}^1 \le 1$) and $U \ge m$ never binds, placing the $k$ resources at locations $\{\tilde l_{j_1},\dots,\tilde l_{j_k}\}$ yields maximum total served demand equal to $\big|\bigcup_{u=1}^{k} S_{j_u}\big|$. Consequently, an optimal single-period allocation of $k$ resources solves MCP directly. Since the construction takes polynomial time and MCP is NP-hard, our DRAP problem is NP-hard.

\textbf{Remark.}
While the reduction uses a single-period setting with $\delta=0$, the full multi-period formulation introduces temporal coupling, energy depletion, and routing costs across $|P|>1$ periods, generalizing static maximum coverage to sequential multi-agent routing under spatiotemporal constraints.

\section{Detailed Structure of GDI-Net}
\label{appendix: detailed GDI-Net}

We provide a detailed description of GDI-Net, introduced in the \emph{Multi-scale State Embedding via GDI-Net} subsection, including its input encoding, architectural components, and multi-scale output design.

\subsection{Input Representation via Concatenated Random Fourier Features}

GDI-Net employs Concatenated Random Fourier Features (CRF) to encode normalized spatiotemporal coordinates $(p,x,y)$, mapping raw coordinates into high-dimensional embeddings capable of capturing intricate spatiotemporal dependencies. Given a spatiotemporal domain of dimensions $(|P|,H,W)$, we separately encode temporal and spatial coordinates using CRF, followed by dedicated neural layers with sine activations.

\textbf{Temporal Encoding.}
The normalized temporal coordinate $p$ is first encoded by random Fourier features:
\begin{equation}
\phi_t(p)=[\sin(2\pi\mathbf{B}_t p),\cos(2\pi\mathbf{B}_t p)],
\end{equation}
where $\mathbf{B}_t\in\mathbb{R}^{d}$ is a randomly initialized, trainable frequency vector. The encoded representation passes through multiple layers, each composed of a linear transformation followed by a sine activation:
\begin{equation}
z_t(p)=\mathrm{MLP}_{t}^{(M)}
\bigl(\sigma(\dots \sigma(\mathrm{MLP}_{t}^{(1)}(\phi_t(p))))\bigr),
\end{equation}
where $\sigma(\cdot)=\sin(\cdot)$ and $M$ denotes the MLP depth.

\textbf{Spatial Encoding.}
Similarly, spatial coordinates $(x,y)$ are encoded using CRF:
\begin{equation}
\begin{split}
\phi_{x,y}(x,y)=[&
\sin(2\pi\mathbf{B}_x x),\cos(2\pi\mathbf{B}_x x),\\
&\sin(2\pi\mathbf{B}_y y),\cos(2\pi\mathbf{B}_y y)],
\end{split}
\end{equation}
where $\mathbf{B}_x,\mathbf{B}_y\in\mathbb{R}^{d}$ are trainable frequency vectors. This representation also passes through sine-activated linear layers:
\begin{equation}
z_s(x,y)=\mathrm{MLP}_{s}^{(M)}
\bigl(\sigma(\dots \sigma(\mathrm{MLP}_{s}^{(1)}(\phi_{x,y}(x,y))))\bigr).
\end{equation}

\subsection{Network Architecture and Fusion}

After independently encoding the temporal and spatial coordinates, their embeddings $z_t(p)$ and $z_s(x,y)$ are concatenated:
\begin{equation}
z(p,x,y)=[z_t(p);z_s(x,y)].
\end{equation}
A subsequent fusion MLP processes the combined embedding to infer demand intensity at each spatiotemporal coordinate:
\begin{equation}
\hat{D}(p,x,y)=\mathrm{MLP}_f(z(p,x,y)).
\end{equation}
The final output tensor, reshaped to $(|P|,H,W)$, represents the predicted spatiotemporal demand intensity across the domain.

\subsection{Multi-Scale Hierarchical Outputs}

To facilitate hierarchical decision-making, GDI-Net generates $S$ multi-resolution outputs through spatial aggregation. Demand maps at coarser scales are computed by average pooling higher-resolution predictions:
\begin{equation}
\hat{D}^{s+1}(p,x,y)=
\frac{1}{|\Omega(x,y)|}
\sum_{(x',y')\in\Omega(x,y)}
\hat{D}^{s}(p,x',y'),
\end{equation}
where $\Omega(x,y)$ denotes the finer-scale spatial cells aggregated into coarser grid cell $(x,y)$ at scale $s+1$.

\subsection{Gradient Computation Using Sobel Filters}

After generating multi-resolution demand maps, we compute spatial gradients using fixed 2D Sobel filters:
\begin{equation}
K_x=
\begin{bmatrix}
-1&0&1\\[-0.1em]
-2&0&2\\[-0.1em]
-1&0&1
\end{bmatrix},
\qquad
K_y=
\begin{bmatrix}
-1&-2&-1\\[-0.1em]
0&0&0\\[-0.1em]
1&2&1
\end{bmatrix}.
\end{equation}
Horizontal and vertical gradients are computed through convolution:
\begin{equation}
\hat{G}_x^s=\operatorname{Conv2d}(\hat{D}^s,K_x),
\qquad
\hat{G}_y^s=\operatorname{Conv2d}(\hat{D}^s,K_y).
\end{equation}
These gradients provide directional guidance toward areas of significant demand variation, enhancing decision efficiency in sparse-reward environments.

\section{First-Order Relevance of Local Gradients}
\label{appendix:gradient-justification}

\begin{proposition}[Period-level first-order relevance of local gradients]
\label{prop:period_grad}
Assume that for a fixed period $p$, the inferred demand field $\hat D(p,\cdot)$ is differentiable with an $L_{\nabla}$-Lipschitz continuous gradient. For a displacement $\Delta l$ from $l=(x,y)$ with $\|\Delta l\|\leq\rho$, the demand variation satisfies
\begin{equation}
\begin{aligned}
\hat D(p,l+\Delta l)-\hat D(p,l)
&=\nabla\hat D(p,l)^\top\Delta l+\epsilon_p,\\
|\epsilon_p|&\leq\frac{L_{\nabla}}{2}\rho^2.
\end{aligned}
\end{equation}
\end{proposition}

By the first-order Taylor expansion with an $L_{\nabla}$-Lipschitz gradient, the remainder is bounded by $L_{\nabla}\|\Delta l\|^2/2$, yielding the stated result. Hence, for small movements within a fixed period, $\nabla\hat D(p,l)^\top\Delta l$ captures the dominant local demand gain. The gradient therefore provides a low-dimensional, decision-oriented summary of the inferred field that is directly aligned with movement actions.

\section{Demand Distribution Shift Analysis}
\label{appendix:distribution-shift}

We compare the September 2018 training period with the October 1--8 holiday evaluation period in Happy Valley's top-10\% salient regions (defined on the training split). Using the eight evaluation days as sampling units, Table~\ref{tab:distribution-shift} in the main text reports mean $\pm$ SD of Jensen--Shannon divergence and spatial Pearson correlation for both raw demand values and gradient magnitudes.

\section{Baselines Description}
\label{baselines description}

For clarity, we describe the evaluated baselines in three categories: heuristics, classic MARL, and structured MARL.

\paragraph{Heuristics.}
We consider three weighted heuristic baselines that balance demand coverage and transportation cost through the trade-off parameter $\delta$.

\textbf{Weighted Greedy (w-Greedy)}
independently selects the next position of each agent by maximizing a weighted objective that combines demand benefit and transportation cost, subject to step and budget constraints.

\begin{algorithm}[t]
\caption{w-Greedy per time step.}
\label{alg:w-greedy}
\begin{algorithmic}[1]
\REQUIRE visible heat map $V$, positions $\{p_j\}$, spent costs $\{c_j\}$,
cost limit $C$, step limit $d$, depot $p_0$, weight $\delta$
\ENSURE next positions $\{p'_j\}$
\STATE $V\leftarrow\mathrm{Normalize}(V)$
\FOR{$j=1$ to $k$}
  \STATE $\mathcal{S}_j\leftarrow
  \{x:\mathrm{step\_cost}(p_j,x)\leq d,\,
  c_j+\mathrm{trip\_cost}(p_j,x,p_0)\leq C\}$
  \IF{$\mathcal{S}_j=\emptyset$}
    \STATE $p'_j\leftarrow p_j$
  \ELSE
    \STATE $p'_j\leftarrow\arg\max_{x\in\mathcal{S}_j}
    [\mathrm{benefit}(V,x)-\delta\cdot
    \mathrm{trip\_cost}(p_j,x,p_0)]$
  \ENDIF
\ENDFOR
\RETURN $\{p'_j\}$
\end{algorithmic}
\end{algorithm}

\textbf{Weighted MBAP (w-MBAP)}
extends greedy selection to one-step global assignment by approximately solving a Multi-level Bottleneck Assignment Problem (MBAP). It jointly assigns agents to high-benefit candidate cells through greedy bipartite matching while enforcing one-to-one assignments under movement and cost constraints.

\begin{algorithm}[t]
\caption{One-step w-MBAP assignment.}
\label{alg:w-mbap}
\begin{algorithmic}[1]
\REQUIRE visible heat map $V$, positions $\{p_j\}$, spent costs $\{c_j\}$,
cost limit $C$, step limit $d$, depot $p_0$, weight $\delta$
\ENSURE next positions $\{p'_j\}$
\STATE $V\leftarrow\mathrm{Normalize}(V)$
\STATE $V'\leftarrow V-\delta\cdot\mathrm{min\_trip\_cost\_to\_cell}$
\STATE $\mathcal{S}\leftarrow\mathrm{TopK}(V',k)$
\FOR{$j=1$ to $k$}
  \FOR{each $x\in\mathcal{S}$}
    \IF{$\mathrm{step\_cost}(p_j,x)>d$ \textbf{or}
    $c_j+\mathrm{trip\_cost}(p_j,x,p_0)>C$}
      \STATE $S_{j,x}\leftarrow-\infty$
    \ELSE
      \STATE $S_{j,x}\leftarrow\mathrm{benefit}(V,x)
      -\delta\cdot\mathrm{trip\_cost}(p_j,x,p_0)$
    \ENDIF
  \ENDFOR
\ENDFOR
\STATE Greedily select the largest $S_{j,x}$ values to form a one-to-one assignment
\STATE Unassigned agents stay in place or select the best feasible fallback
\RETURN $\{p'_j\}$
\end{algorithmic}
\end{algorithm}

\textbf{Weighted EADS (w-EADS)}~\cite{ruan2020dynamic}
assigns agents toward high-demand regions using a handcrafted priority rule. It does not learn from interaction and lacks adaptive inter-agent coordination.

\paragraph{Classic MARL.}
\textbf{MAPPO}~\cite{mappo} applies centralized training with decentralized execution using a shared critic, but suffers from scalability degradation as the number of agents grows.
\textbf{VDN}~\cite{VDN} linearly decomposes the joint Q-function into per-agent Q-values.
\textbf{QMIX}~\cite{QMIX} extends VDN with a monotonic mixing network, enabling more expressive coordination at the cost of higher training complexity.
\textbf{QPLEX}~\cite{qplex} further relaxes monotonicity constraints through a duplex dueling architecture.

\paragraph{Structured MARL.}
\textbf{GridNet}~\cite{GridNet} employs a grid-wise encoder--decoder architecture that processes the demand map through stacked convolutions, enabling implicit spatial coordination through large receptive fields.
\textbf{HMF}~\cite{HMF} adopts a two-level hierarchical mean-field formulation in which attention-based Q-networks coordinate agents within groups and a high-level controller manages inter-group interactions.
\textbf{MDPO}~\cite{MDPO} addresses partial observability through decentralized policy optimization with structured neighborhood communication; in our setting, agents are modeled on a fully connected communication graph.
\textbf{DyPS}~\cite{DyPS} dynamically groups agents and shares parameters within adaptive clusters to improve multi-agent coordination in spatio-temporal resource allocation, without multi-scale gradient guidance.

For fair comparison, all learning-based baselines adopt the same GDI-Net demand inputs where applicable, excluding the multi-scale gradient signals unique to HGRL.

\section{Additional Ablation Results}
\label{appendix:agent-count-ablation}

\begin{figure}[t]
    \centering
    \includegraphics[width=1\linewidth]{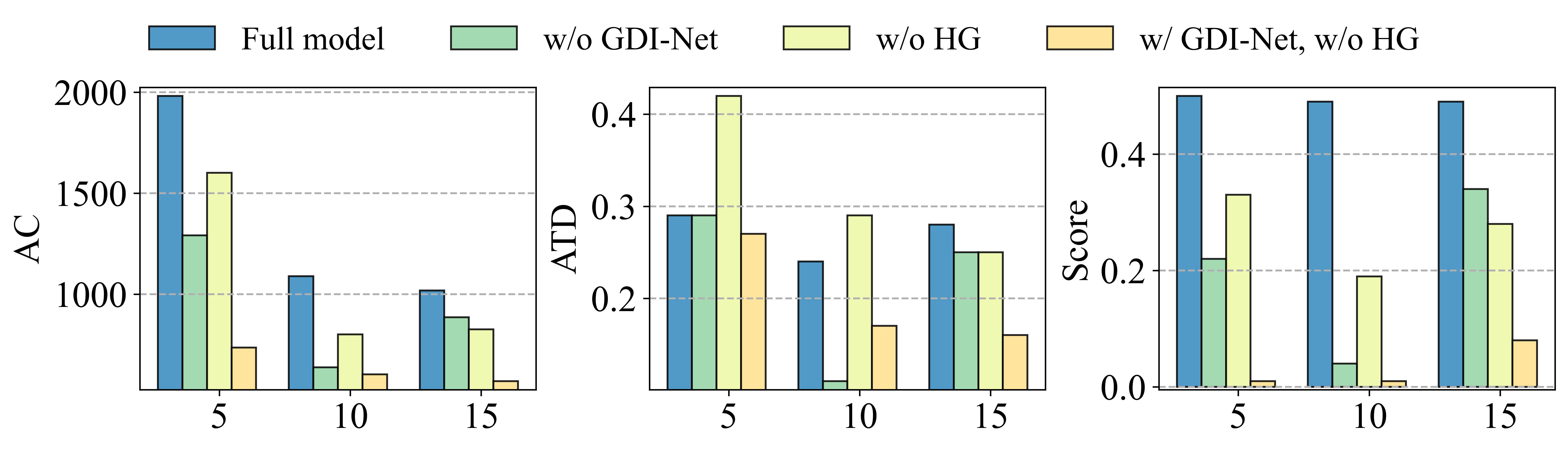}
    \caption{TaxiBJ ablation across $|N|=5,10,15$ agents.}
    \label{fig:agent-count-ablation}
\end{figure}

Figure~\ref{fig:agent-count-ablation} complements Table~\ref{tab:component_ablation} with four variants over $|N|=5,10,15$ agents on TaxiBJ. This sweep reports the normalized composite Score (min--max scaled AC minus scaled ATD, equally weighted by 0.5). The full model achieves the highest AC and Score at every tested fleet size, whereas removing both HG and GDI-Net yields the lowest Score throughout. Because $|N|$ and the composite metric differ from Table~\ref{tab:component_ablation}, this sweep illustrates fleet-size trends rather than a direct numerical match to the standard $N=10$ objective table.

\section{Limitations and Future Work}
\label{appendix:limitations}

While the proposed hierarchical structure is effective for region-level demand coverage in grid-based DRAPs, it abstracts away individual request--vehicle pairing and road-network routing constraints. Future work will extend HGRL to order-level ride-matching on graph networks and warehouse robot scheduling to evaluate its generality across broader operational domains.

%% file: HGRL.bib
@article{he2018vehicle,
  title={Vehicle scheduling under stochastic trip times: An approximate dynamic programming approach},
  author={He, Fang and Yang, Jie and Li, Meng},
  journal={Transportation Research Part C: Emerging Technologies},
  volume={96},
  pages={144--159},
  year={2018},
  publisher={Elsevier}
}

@article{wu2021mitigating,
  title={Mitigating unfairness in urban rail transit operation: A mixed-integer linear programming approach},
  author={Wu, Yinghui and Yang, Hai and Zhao, Shuo and Shang, Pan},
  journal={Transportation Research Part B: Methodological},
  volume={149},
  pages={418--442},
  year={2021},
  publisher={Elsevier}
}

@inproceedings{dyps,
author = {Wang, Jingwei and Hao, Qianyue and Huang, Wenzhen and Fan, Xiaochen and Tang, Zhentao and Wang, Bin and Hao, Jianye and Li, Yong},
title = {DyPS: Dynamic Parameter Sharing in Multi-Agent Reinforcement Learning for Spatio-Temporal Resource Allocation},
year = {2024},
isbn = {9798400704901},
publisher = {Association for Computing Machinery},
address = {New York, NY, USA},
url = {https://doi.org/10.1145/3637528.3672052},
doi = {10.1145/3637528.3672052},
booktitle = {Proceedings of the 30th ACM SIGKDD Conference on Knowledge Discovery and Data Mining},
pages = {3128–3139},
numpages = {12},
location = {Barcelona, Spain},
series = {KDD '24}
}

@article{mappo,
  title   = {The Surprising Effectiveness of PPO in Cooperative Multi-Agent Games},
  author  = {Yu, Chao and Velu, Akash and Vinitsky, Eugene and Gao, Jiaxuan and Wang, Yu and Bayen, Alexandre M. and Wu, Yi},
  journal = {arXiv preprint arXiv:2103.01955},
  year    = {2021},
  eprint  = {2103.01955},
  archivePrefix = {arXiv}
}

@article{qplex,
  title   = {QPLEX: Duplex Dueling Multi-Agent Q-Learning},
  author  = {Wang, Jianhao and Ren, Zhizhou and Liu, Terry and Yu, Yang and Zhang, Chongjie},
  journal = {arXiv preprint arXiv:2008.01062},
  year    = {2020},
  eprint  = {2008.01062},
  archivePrefix = {arXiv}
}

@article{liu2019switching,
  title={A switching-based adaptive dynamic programming method to optimal traffic signaling},
  author={Liu, Di and Yu, Wenwu and Baldi, Simone and Cao, Jinde and Huang, Wei},
  journal={IEEE Transactions on Systems, Man, and Cybernetics: Systems},
  volume={50},
  number={11},
  pages={4160--4170},
  year={2019},
  publisher={IEEE}
}

@article{ruan2020dynamic,
  title={Dynamic public resource allocation based on human mobility prediction},
  author={Ruan, Sijie and Bao, Jie and Liang, Yuxuan and Li, Ruiyuan and He, Tianfu and Meng, Chuishi and Li, Yanhua and Wu, Yingcai and Zheng, Yu},
  journal={Proceedings of the ACM on interactive, mobile, wearable and ubiquitous technologies},
  volume={4},
  number={1},
  pages={1--22},
  year={2020},
  publisher={ACM New York, NY, USA}
}

@article{liu2022new,
  title={New MDP Model and Learning Algorithm for Bus Scheduling Problem with Conditional Signal Priority},
  author={Liu, Ming and Zhao, Yecheng and Chu, Feng and Zheng, Feifeng and Chu, Chengbin},
  journal={IFAC-PapersOnLine},
  volume={55},
  number={10},
  pages={3160--3165},
  year={2022},
  publisher={Elsevier}
}

@article{he2014dynamic,
  title={Dynamic resource allocation problem for transportation network evacuation},
  author={He, Xiaozheng and Peeta, Srinivas},
  journal={Networks and Spatial Economics},
  volume={14},
  pages={505--530},
  year={2014},
  publisher={Springer}
}

@article{TaxiBJ, title={Deep Spatio-Temporal Residual Networks for Citywide Crowd Flows Prediction}, volume={31}, url={https://ojs.aaai.org/index.php/AAAI/article/view/10735}, DOI={10.1609/aaai.v31i1.10735}, abstractNote={ &lt;p&gt; Forecasting the flow of crowds is of great importance to traffic management and public safety, and very challenging as it is affected by many complex factors, such as inter-region traffic, events, and weather. We propose a deep-learning-based approach, called ST-ResNet, to collectively forecast the inflow and outflow of crowds in each and every region of a city. We design an end-to-end structure of ST-ResNet based on unique properties of spatio-temporal data. More specifically, we employ the residual neural network framework to model the temporal closeness, period, and trend properties of crowd traffic. For each property, we design a branch of residual convolutional units, each of which models the spatial properties of crowd traffic. ST-ResNet learns to dynamically aggregate the output of the three residual neural networks based on data, assigning different weights to different branches and regions. The aggregation is further combined with external factors, such as weather and day of the week, to predict the final traffic of crowds in each and every region. Experiments on two types of crowd flows in Beijing and New York City (NYC) demonstrate that the proposed ST-ResNet outperforms six well-known methods. &lt;/p&gt; }, number={1}, journal={Proceedings of the AAAI Conference on Artificial Intelligence}, author={Zhang, Junbo and Zheng, Yu and Qi, Dekang}, year={2017}, month={Feb.} }

@inproceedings{VDN,
author = {Sunehag, Peter and Lever, Guy and Gruslys, Audrunas and Czarnecki, Wojciech Marian and Zambaldi, Vinicius and Jaderberg, Max and Lanctot, Marc and Sonnerat, Nicolas and Leibo, Joel Z. and Tuyls, Karl and Graepel, Thore},
title = {Value-Decomposition Networks For Cooperative Multi-Agent Learning Based On Team Reward},
year = {2018},
publisher = {International Foundation for Autonomous Agents and Multiagent Systems},
address = {Richland, SC},
booktitle = {Proceedings of the 17th International Conference on Autonomous Agents and MultiAgent Systems},
pages = {2085–2087},
numpages = {3},
location = {Stockholm, Sweden},
series = {AAMAS '18}
}

@misc{QMIX,
      title={QMIX: Monotonic Value Function Factorisation for Deep Multi-Agent Reinforcement Learning}, 
      author={Tabish Rashid and Mikayel Samvelyan and Christian Schroeder de Witt and Gregory Farquhar and Jakob Foerster and Shimon Whiteson},
      year={2018},
      eprint={1803.11485},
      archivePrefix={arXiv},
      primaryClass={cs.LG},
      url={https://arxiv.org/abs/1803.11485}, 
}

@article{FBS,
title = {Dynamic scheduling of flexible bus services with hybrid requests and fairness: Heuristics-guided multi-agent reinforcement learning with imitation learning},
journal = {Transportation Research Part B: Methodological},
volume = {190},
pages = {103069},
year = {2024},
issn = {0191-2615},
doi = {https://doi.org/10.1016/j.trb.2024.103069},
url = {https://www.sciencedirect.com/science/article/pii/S0191261524001930},
author = {Weitiao Wu and Yanchen Zhu and Ronghui Liu}
}

@misc{FuNs,
      title={FeUdal Networks for Hierarchical Reinforcement Learning}, 
      author={Alexander Sasha Vezhnevets and Simon Osindero and Tom Schaul and Nicolas Heess and Max Jaderberg and David Silver and Koray Kavukcuoglu},
      year={2017},
      eprint={1703.01161},
      archivePrefix={arXiv},
      primaryClass={cs.AI},
      url={https://arxiv.org/abs/1703.01161}, 
}

@article{STINR,
   title={Spatiotemporal implicit neural representation as a generalized traffic data learner},
   volume={169},
   ISSN={0968-090X},
   url={http://dx.doi.org/10.1016/j.trc.2024.104890},
   DOI={10.1016/j.trc.2024.104890},
   journal={Transportation Research Part C: Emerging Technologies},
   publisher={Elsevier BV},
   author={Nie, Tong and Qin, Guoyang and Ma, Wei and Sun, Jian},
   year={2024},
   month=dec, pages={104890} }

@article{saadi2025survey,
  title={A survey of reinforcement and deep reinforcement learning for coordination in intelligent traffic light control},
  author={Saadi, Aicha and Abghour, Noureddine and Chiba, Zouhair and Moussaid, Khalid and Ali, Saadi},
  journal={Journal of Big Data},
  volume={12},
  number={1},
  pages={1--20},
  year={2025},
  publisher={Springer}
}

@article{liu2023reinforcement,
  title={A reinforcement learning-based approach for online bus scheduling},
  author={Liu, Yingzhuo and Zuo, Xingquan and Ai, Guanqun and Liu, Yahong},
  journal={Knowledge-Based Systems},
  volume={271},
  pages={110584},
  year={2023},
  publisher={Elsevier}
}

@article{guo2024efficient,
  title={Efficient inventory routing for Bike-Sharing Systems: A combinatorial reinforcement learning framework},
  author={Guo, Yuhan and Li, Jinning and Xiao, Linfan and Allaoui, Hamid and Choudhary, Alok and Zhang, Lufang},
  journal={Transportation research part E: logistics and transportation review},
  volume={182},
  pages={103415},
  year={2024},
  publisher={Elsevier}
}

@inproceedings{pan2019deep,
  title={A deep reinforcement learning framework for rebalancing dockless bike sharing systems},
  author={Pan, Ling and Cai, Qingpeng and Fang, Zhixuan and Tang, Pingzhong and Huang, Longbo},
  booktitle={Proceedings of the AAAI conference on artificial intelligence},
  volume={33},
  pages={1393--1400},
  year={2019}
}

@article{sulistyo2025deep,
  title={Deep Reinforcement Learning-Based Algorithm for Dynamic Resource Allocation in Edge Computing},
  author={Sulistyo, Muhammad Adi and Setiawan, Doni},
  journal={Journal of Algorithm and Computing},
  volume={1},
  number={01},
  pages={13--22},
  year={2025}
}

@article{datta2021greedy,
  title={Greedy Load Balancing for Cloud Computing Framework},
  author={Datta, Jayanta and Pan, Indrajit},
  journal={Indian Journal of Computer Science and Engineering},
  year={2021}
}

@article{kumar2021resource,
  title={Resource-efficient load-balancing framework for cloud data center networks},
  author={Kumar, Jitendra and Singh, Ashutosh Kumar and Mohan, Anand},
  journal={Etri Journal},
  volume={43},
  number={1},
  pages={53--63},
  year={2021},
  publisher={Wiley Online Library}
}

@article{ren2022multi,
  title={A multi-agent reinforcement learning method with route recorders for vehicle routing in supply chain management},
  author={Ren, Lei and Fan, Xiaoyang and Cui, Jin and Shen, Zhen and Lv, Yisheng and Xiong, Gang},
  journal={IEEE Transactions on Intelligent Transportation Systems},
  volume={23},
  number={9},
  pages={16410--16420},
  year={2022},
  publisher={IEEE}
}

@article{feige1998threshold,
  title={A threshold of ln n for approximating set cover},
  author={Feige, Uriel},
  journal={Journal of the ACM (JACM)},
  volume={45},
  number={4},
  pages={634--652},
  year={1998},
  publisher={ACM New York, NY, USA}
}

@article{wu2020multi,
  title={Multi-agent deep reinforcement learning for urban traffic light control in vehicular networks},
  author={Wu, Tong and Zhou, Pan and Liu, Kai and Yuan, Yali and Wang, Xiumin and Huang, Huawei and Wu, Dapeng Oliver},
  journal={IEEE Transactions on Vehicular Technology},
  volume={69},
  number={8},
  pages={8243--8256},
  year={2020},
  publisher={IEEE}
}

@inproceedings{wei2019presslight,
  title={Presslight: Learning max pressure control to coordinate traffic signals in arterial network},
  author={Wei, Hua and Chen, Chacha and Zheng, Guanjie and Wu, Kan and Gayah, Vikash and Xu, Kai and Li, Zhenhui},
  booktitle={Proceedings of the 25th ACM SIGKDD international conference on knowledge discovery \& data mining},
  pages={1290--1298},
  year={2019}
}

@article{Gendron2009loc,
title = {Formulations and relaxations for a multi-echelon capacitated location–distribution problem},
journal = {Computers \& Operations Research},
volume = {36},
number = {5},
pages = {1335-1355},
year = {2009},
note = {Selected papers presented at the Tenth International Symposium on Locational Decisions (ISOLDE X)},
issn = {0305-0548},
doi = {https://doi.org/10.1016/j.cor.2008.02.009},
url = {https://www.sciencedirect.com/science/article/pii/S0305054808000282},
author = {Bernard Gendron and Frédéric Semet},
}

@misc{Chen2010loc,
      title={On the Approximability of Budget Feasible Mechanisms}, 
      author={Ning Chen and Nick Gravin and Pinyan Lu},
      year={2010},
      eprint={1007.3801},
      archivePrefix={arXiv},
      primaryClass={cs.GT},
      url={https://arxiv.org/abs/1007.3801}, 
}

@article{Jarboui2013loc,
title = {Variable neighborhood search for location routing},
journal = {Computers \& Operations Research},
volume = {40},
number = {1},
pages = {47-57},
year = {2013},
issn = {0305-0548},
doi = {https://doi.org/10.1016/j.cor.2012.05.009},
url = {https://www.sciencedirect.com/science/article/pii/S0305054812001128},
author = {Bassem Jarboui and Houda Derbel and Saïd Hanafi and Nenad Mladenović},
}

@inproceedings{Wen2018rl,
author = {Mao, Xiaowei and Wen, Haomin and Zhang, Hengrui and Wan, Huaiyu and Wu, Lixia and Zheng, Jianbin and Hu, Haoyuan and Lin, Youfang},
title = {DRL4Route: A Deep Reinforcement Learning Framework for Pick-up and Delivery Route Prediction},
year = {2023},
isbn = {9798400701030},
publisher = {Association for Computing Machinery},
address = {New York, NY, USA},
url = {https://doi.org/10.1145/3580305.3599811},
doi = {10.1145/3580305.3599811},
booktitle = {Proceedings of the 29th ACM SIGKDD Conference on Knowledge Discovery and Data Mining},
pages = {4628–4637},
numpages = {10},
location = {Long Beach, CA, USA},
series = {KDD '23}
}

@inproceedings{zhang2021rl,
author = {Zhang, Weijia and Liu, Hao and Wang, Fan and Xu, Tong and Xin, Haoran and Dou, Dejing and Xiong, Hui},
title = {Intelligent Electric Vehicle Charging Recommendation Based on Multi-Agent Reinforcement Learning},
year = {2021},
isbn = {9781450383127},
publisher = {Association for Computing Machinery},
address = {New York, NY, USA},
url = {https://doi.org/10.1145/3442381.3449934},
doi = {10.1145/3442381.3449934},
booktitle = {Proceedings of the Web Conference 2021},
pages = {1856–1867},
numpages = {12},
location = {Ljubljana, Slovenia},
series = {WWW '21}
}

@article{zhong2025rl, 
title={Adaptive Multi-Faceted Service Capabilities Co-Prediction for Nationwide Terminal Stations in Logistics}, volume={39}, url={https://ojs.aaai.org/index.php/AAAI/article/view/35079}, DOI={10.1609/aaai.v39i27.35079}, abstractNote={Estimating service capabilities for logistics terminal stations is essential for guiding operations adjustments to enhance customer experience. However, existing studies often focus on isolated metrics like on-time delivery or complaint rates, each reflecting a specific aspect of service capabilities. To provide a more comprehensive evaluation, we design AdaService, an Adaptive multi-faceted Service capabilities co-estimation framework. We begin by constructing Multi-faceted Hypergraph to encode stations using multiple performance metrics. We then introduce a Multi-faceted Hypergraph Convolution Network (MHCN) to capture the heterogeneous service capabilities across stations, providing a comprehensive capabilities representation. Finally, we apply an Adaptive Multi-faceted Estimation module that uses multi-task learning to model dynamic interactions among these metrics, enhancing predictive accuracy.
Extensive evaluation with real-world data collected from nationwide stations in a leading logistics company in China demonstrates that AdaService significantly outperforms state-of-the-art methods, improving estimation accuracy for on-time delivery, on-time pick-up, and complaint rates by up to 18.98%, 9.30%, and 39.62%.}, number={27}, journal={Proceedings of the AAAI Conference on Artificial Intelligence}, author={Zhong, Shuxin and Liu, Kimberly and Lyu, Wenjun and Wang, Haotian and Wang, Guang and Liu, Yunhuai and He, Tian and Yang, Yu and Zhang, Desheng}, year={2025}, month={Apr.}, pages={28557-28565} }

@INPROCEEDINGS{wang2024rl,
  author={Wang, Shuliang and Tang, Song and Ruan, Sijie and Long, Cheng and Liang, Yuxuan and Li, Qi and Yuan, Ziqiang and Bao, Jie and Zheng, Yu},
  booktitle={2024 IEEE 40th International Conference on Data Engineering (ICDE)}, 
  title={Urban Sensing for Multi-Destination Workers via Deep Reinforcement Learning}, 
  year={2024},
  volume={},
  number={},
  pages={4167-4179},
  doi={10.1109/ICDE60146.2024.00318}}

@ARTICLE{jiangkaige2024rl,
  author={Jiang, Kaige and Wang, Yingjie and Wang, Haipeng and Liu, Zhaowei and Han, Qilong and Zhou, Ao and Xiang, Chaocan and Cai, Zhipeng},
  journal={IEEE Transactions on Computational Social Systems}, 
  title={A Reinforcement Learning-Based Incentive Mechanism for Task Allocation Under Spatiotemporal Crowdsensing}, 
  year={2024},
  volume={11},
  number={2},
  pages={2179-2189},
  doi={10.1109/TCSS.2023.3263821}}

@ARTICLE{cai2024rl,
  author={Cai, Zekun and Jiang, Renhe and Lian, Xinlei and Yang, Chuang and Wang, Zhaonan and Fan, Zipei and Tsubouchi, Kota and Kobayashi, Hill Hiroki and Song, Xuan and Shibasaki, Ryosuke},
  journal={IEEE Transactions on Mobile Computing}, 
  title={Forecasting Citywide Crowd Transition Process via Convolutional Recurrent Neural Networks}, 
  year={2024},
  volume={23},
  number={5},
  pages={5433-5445},
  doi={10.1109/TMC.2023.3310789}}

@inproceedings{Hu2018rl,
author = {Hu, Yujing and Da, Qing and Zeng, Anxiang and Yu, Yang and Xu, Yinghui},
title = {Reinforcement Learning to Rank in E-Commerce Search Engine: Formalization, Analysis, and Application},
year = {2018},
isbn = {9781450355520},
publisher = {Association for Computing Machinery},
address = {New York, NY, USA},
url = {https://doi.org/10.1145/3219819.3219846},
doi = {10.1145/3219819.3219846},
booktitle = {Proceedings of the 24th ACM SIGKDD International Conference on Knowledge Discovery \& Data Mining},
pages = {368–377},
numpages = {10},
location = {London, United Kingdom},
series = {KDD '18}
}

@inproceedings{Zhang2017rl,
  author    = {Zongzhang Zhang and Zhiyuan Pan and Mykel J. Kochenderfer},
  title     = {Weighted Double Q-learning},
  booktitle = {Proceedings of the Twenty-Sixth International Joint Conference on
               Artificial Intelligence, {IJCAI-17}},
  pages     = {3455--3461},
  year      = {2017},
  doi       = {10.24963/ijcai.2017/483},
  url       = {https://doi.org/10.24963/ijcai.2017/483},
}

@article{zhang2015rl, 
title={PLEASE: Palm Leaf Search for POMDPs with Large Observation Spaces}, volume={25}, url={https://ojs.aaai.org/index.php/ICAPS/article/view/13706}, DOI={10.1609/icaps.v25i1.13706}, abstractNote={ &lt;p&gt; Trial-based asynchronous value iteration algorithms for large Partially Observable Markov Decision Processes (POMDPs), such as HSVI2, FSVI and SARSOP, have made impressive progress in the past decade. In the forward exploration phase of these algorithms, only the outcome that has the highest potential impact is searched. This paper provides a novel approach, called Palm LEAf SEarch (PLEASE), which allows the selection of more than one outcome when their potential impacts are close to the highest one. Compared with existing trial-based algorithms, PLEASE can save considerable time to propagate the bound improvements of beliefs in deep levels of the search tree to the root belief because of fewer point-based value backups. Experiments show that PLEASE scales up SARSOP, one of the fastest algorithms, by orders of magnitude on some POMDP tasks with large observation spaces. &lt;/p&gt; }, number={1}, journal={Proceedings of the International Conference on Automated Planning and Scheduling}, author={Zhang, Zongzhang and Hsu, David and Lee, Wee Sun and Lim, Zhan Wei and Bai, Aijun}, year={2015}, month={Apr.}, pages={249-257} }

@inproceedings{zhang2014rl,
author = {Zhang, Zongzhang and Hsu, David and Lee, Wee Sun},
title = {Covering number for efficient heuristic-based pomdp planning},
year = {2014},
publisher = {JMLR.org},
booktitle = {Proceedings of the 31st International Conference on International Conference on Machine Learning - Volume 32},
pages = {I–28–I–36},
location = {Beijing, China},
series = {ICML'14}
}

@article{ji2019rl,
author = {Ji, Shenggong and Zheng, Yu and Wang, Zhaoyuan and Li, Tianrui},
title = {A Deep Reinforcement Learning-Enabled Dynamic Redeployment System for Mobile Ambulances},
year = {2019},
issue_date = {March 2019},
publisher = {Association for Computing Machinery},
address = {New York, NY, USA},
volume = {3},
number = {1},
url = {https://doi.org/10.1145/3314402},
doi = {10.1145/3314402},
journal = {Proc. ACM Interact. Mob. Wearable Ubiquitous Technol.},
month = mar,
articleno = {15},
numpages = {20}
}

@article{ji2020rl,
title = {Spatio-temporal feature fusion for dynamic taxi route recommendation via deep reinforcement learning},
journal = {Knowledge-Based Systems},
volume = {205},
pages = {106302},
year = {2020},
issn = {0950-7051},
doi = {https://doi.org/10.1016/j.knosys.2020.106302},
url = {https://www.sciencedirect.com/science/article/pii/S0950705120304731},
author = {Shenggong Ji and Zhaoyuan Wang and Tianrui Li and Yu Zheng}
}

@article{HMF, title={Hierarchical Mean-Field Deep Reinforcement Learning for Large-Scale Multiagent Systems}, volume={37}, url={https://ojs.aaai.org/index.php/AAAI/article/view/26387}, DOI={10.1609/aaai.v37i10.26387}, abstractNote={Learning for efficient coordination in large-scale multiagent systems suffers from the problem of the curse of dimensionality due to the exponential growth of agent interactions. Mean-Field (MF)-based methods address this issue by transforming the interactions within the whole system into a single agent played with the average effect of its neighbors. However, considering the neighbors merely by their average may ignore the varying influences of each neighbor, and learning with this kind of local average effect would likely lead to inferior system performance due to lack of an efficient coordination mechanism in the whole population level. In this work, we propose a Hierarchical Mean-Field (HMF) learning framework to further improve the performance of existing MF methods. The basic idea is to approximate the average effect for a sub-group of agents by considering their different influences within the sub-group, and realize population-level coordination through the interactions among different sub-groups. Empirical studies show that HMF significantly outperforms existing baselines on both challenging cooperative and mixed cooperative-competitive tasks with different scales of agent populations.}, number={10}, journal={Proceedings of the AAAI Conference on Artificial Intelligence}, author={Yu, Chao}, year={2023}, month={Jun.}, pages={11744-11752} }

@InProceedings{GridNet,
  title = 	 {Grid-Wise Control for Multi-Agent Reinforcement Learning in Video Game {AI}},
  author =       {Han, Lei and Sun, Peng and Du, Yali and Xiong, Jiechao and Wang, Qing and Sun, Xinghai and Liu, Han and Zhang, Tong},
  booktitle = 	 {Proceedings of the 36th International Conference on Machine Learning},
  pages = 	 {2576--2585},
  year = 	 {2019},
  editor = 	 {Chaudhuri, Kamalika and Salakhutdinov, Ruslan},
  volume = 	 {97},
  series = 	 {Proceedings of Machine Learning Research},
  month = 	 {09--15 Jun},
  publisher =    {PMLR},
  url = 	 {https://proceedings.mlr.press/v97/han19a.html}
}

@Article{MDPO,
author={Ma, Chengdong
and Li, Aming
and Du, Yali
and Dong, Hao
and Yang, Yaodong},
title={Efficient and scalable reinforcement learning for large-scale network control},
journal={Nature Machine Intelligence},
year={2024},
month={Sep},
day={01},
volume={6},
number={9},
pages={1006-1020},
issn={2522-5839},
doi={10.1038/s42256-024-00879-7},
url={https://doi.org/10.1038/s42256-024-00879-7}
}
